%% file: main.tex
\pdfoutput=1
\documentclass[10pt,twocolumn,letterpaper]{article}

\usepackage[pagenumbers]{wacv} 
\usepackage[accsupp]{axessibility}  
\input{preamble}

\definecolor{wacvblue}{rgb}{0.21,0.49,0.74}
\usepackage[pagebackref,breaklinks,colorlinks,allcolors=wacvblue]{hyperref}
\usepackage{algorithm}
\usepackage{algpseudocode}
\usepackage{tabularx,array,microtype}

\def\wacvPaperID{*****} 
\def\confName{WACV}
\def\confYear{2027}

\title{Data Efficient Image Synthesis For InfraRed Target Recognition via PCA Back-Projection}

\author{
Surendar Devasundaram$^{1}$ \quad
Thierry Fournel$^{2}$ \quad
Vijayakumar Bhagavatula$^{3}$ \quad
Abhijit Mahalanobis$^{1}$\\[4pt]
$^{1}$University of Arizona \quad
$^{2}$Université Jean Monnet \quad
$^{3}$Carnegie Mellon University\\[3pt]
{\tt\small
\{surdev, amahalan\}@arizona.edu \quad
fournel@univ-st-etienne.fr \quad
vk16@andrew.cmu.edu}}

\newcommand{\IEEECopyrightYear}{2027}
\newcommand{\arxivcopyrightnotice}{\textcopyright\ \IEEECopyrightYear\ IEEE. Personal use of this material is permitted. Permission from IEEE must be obtained for all other uses, in any current or future media, including reprinting/republishing this material for advertising or promotional purposes, creating new collective works, for resale or redistribution to servers or lists, or reuse of any copyrighted component of this work in other works.}
\makeatletter
\patchcmd{\@maketitle}{\vspace*{12pt}}{\vspace*{5pt}\par\noindent\parbox{\textwidth}{\footnotesize\raggedright\arxivcopyrightnotice}\par\vspace*{10pt}}{}{\PackageError{arxiv}{Could not insert copyright notice}{Check wacv.sty title definition.}}
\makeatother

\begin{document}
\maketitle
\input{sec/0_abstract}    
\input{sec/1_intro}

\input{sec/2_related_work}
\input{sec/3_method}

\input{sec/4_experiments}

\input{sec/5_comp_ablation}
\input{sec/6_conclusion}
{
    \small
    \bibliographystyle{ieeenat_fullname}
    \bibliography{main}
}

\end{document}

%% file: preamble.tex
\usepackage{booktabs}
\usepackage{multirow}
\usepackage{graphicx}

%% file: sec/0_abstract.tex
\begin{abstract}
Automatic detection and recognition of ground targets is needed in many geo-sensing applications  for rapidly obtaining actionable information from vast amounts of geo-spatial data. In particular, infra-red (IR) imagery from airborne platforms and satellites is of particular interest for night time observations when visible band sensors are ineffective. However, the design of automatic target recognition (ATR) classifiers for IR imagery is often hampered by the scarcity of labeled data. Extensive data collection using specialized platforms and long-range sensors are also cost prohibitive. One avenue for alleviating the shortage of IR data for training classifiers, is to generate synthetic imagery using the available (albeit limited) real data. Although recent methods have relied on visible-to-infrared translation or large pretrained generative priors, such approaches are not well suited for settings in which only a small set of observations is available for training. To address image synthesis in data-limited conditions, \textit{we demonstrate that realistic new images can be produced by mapping noise into images via iterative back-projections (IBP) in the PCA}\footnote{The principal component analysis (PCA) features are the coefficients used to approximate the training images as linear combinations of the basis images.} \textit{domain}. PCA features provide a compact low dimensional representation, thereby eliminating the need for an encoder network. The IBP technique enables the decoder to learn a step-wise trajectory between the noise and image distributions along the PCA manifold. Specifically, noise is initialized as a Gaussian distribution using mean and covariance of the PCA features. At each step, the generated image is projected back into the same PCA space and is iteratively refined to form a realistic image. Our goal is not to produce photorealistic images, but to generate additional IR images that can be used along with the available real data to train the classifier. We evaluate the proposed approach using a publicly available dataset of medium-wave (MW) IR images of targets. We compare the results against conventional data augmentation techniques and diffusion-based based methods for image synthesis. We show that the synthetic images generated by the proposed method substantially improved classifier performance in all cases, while achieving approximately $260\times$ higher generation throughput using $2.45\times$ fewer parameters than the evaluated diffusion baselines.
\end{abstract}

%% file: sec/1_intro.tex
\section{Introduction}

Recent advances in deep learning have improved IR target detection, segmentation, and recognition, including challenging small targets in low-signal conditions~\cite{yang2025deep,gu2025mdsf}. For geospatial applications, imaging infra-red sensors enable object detection and recognition at long ranges, particularly during the night when visible band sensors have limited utility. Unfortunately, this is hampered by the general scarcity of labeled IR data for training classifiers for ATR. Unlike RGB data, IR observations require specialized sensors and collection protocols, and therefore difficult to acquire and distribute at scale. The effects of this are particularly pronounced for IR target recognition, where the available imagery may be sparse across target classes, standoff ranges, and viewing geometries. Consequently, IR ATR systems are frequently trained with datasets that are small by modern deep-learning standards, motivating data-efficient learning and synthetic data augmentation~\cite{kang2020lightweight,kim2022gan,samietal2023}.

Recent IR synthesis methods increasingly exploit information from the visible domain. Approaches such as PID~\cite{mao2026pid}, DiffV2IR~\cite{ran2025diffv2ir}, and F-ViTA~\cite{paranjape2026fvita} use visible imagery, pretrained visual representations, or large generative priors to synthesize IR observations. Such methods are valuable when external visible-domain information is available, but they do not address settings which contain only limited IR observations. Training high-capacity generative models directly in this regime is also difficult: GANs can suffer from mode collapse, while diffusion models become increasingly susceptible to overfitting or memorization as the target-domain dataset decreases~\cite{barsha2025modecollapse,bonnaire2025memorization}. These challenges motivate generative models that explicitly constrain the learning problem rather than estimating the complete image distribution using a large network model.

We assert that even in low-data conditions, class-specific variability can be effectively represented in a low dimensional subspace such as the PCA, which can then be used for generating novel views of targets. Based on this formulation, we propose a class-specific decoder with IBP that learns a \textit{step-wise trajectory} between the noise and image distributions along the PCA manifold. The PCA basis is first estimated separately for each class, and its coefficients are modeled by a multivariate Gaussian distribution. At the start of the training process, instantiations of random samples drawn from this distribution are presented to the decoder network. Instead of generating an image in a single pass, the decoder's output is projected back into the same PCA space and the feature vector is supplied again to the decoder as a new input, resulting in an iterative step-wise refinement process. Experiments were performed using a MWIR data set released by DSIAC~\cite{dsiac_atr_database}. This dataset contains images of ten different targets, collected at different ranges while driving around a circular racetrack. The data was partitioned such that different ranges were used for training and validation/testing purposes. We first trained and tested the classifier using the available real data to establish a baseline performance. It should be noted that classifier was implemented using two different types of architectures, viz MobileNetV2, a convolutional neural network backbone, and DeiT-Tiny, a vision transformer. In all cases, the generator was trained using the available real training images and then used for generating new synthetic images for training the classifier. The performance of the classifier trained with synthetic data was compared to the previously obtained baseline. For comparison, we also generated synthetic images using denoising diffusion probabilistic models (DDPM)~\cite{ho2020denoising} trained with the available real images. 
The main contributions of our work are:
\begin{itemize}
    \item A novel method PCA-IBP for image generation using iterative back projection in the PCA subspace. The proposed approach is particularly applicable when comparatively less training data is available.

    \item Application of the proposed method for generating synthetic images for training IR ATR classifiers. We show that performance of the ATR is substantially improved when the synthetic data generated by the proposed method is included in the training process.

    \item Detailed comparison with other synthetic data generation and augmentation techniques, including diffusion-based image generators. The results show that the proposed method achieves better accuracy with {$260\times$} higher generation throughput using $2.45\times$ fewer parameters than the evaluated diffusion baselines.
\end{itemize}

%% file: sec/2_related_work.tex
\section{Related Work}
\label{sec:related_work}

Synthetic infrared imagery has been generated using both physics-based simulation and data-driven models. Physics-based approaches model target geometry, materials, atmospheric propagation, background conditions, and sensor characteristics to produce controlled observations for recognition systems. Learning-based approaches instead estimate the image distribution directly from data using autoencoders, GANs, and, more recently, diffusion models.

Synthetic imagery has also been investigated specifically for downstream IR recognition. Arif and Mahalanobis generated novel MWIR target views by modifying the latent representation of a convolutional encoder--decoder and evaluated the resulting samples for ATR on real imagery~\cite{arif2021infrared}. Perez et al. similarly studied synthetic IR imagery for training detection and recognition systems evaluated on field-collected data~\cite{perez2023generating}. These works demonstrate the potential value of synthetic augmentation for IR recognition, but rely on learned latent representations rather than an explicitly estimated statistical image subspace.

\begin{figure*}[t]
    \centering
    \includegraphics[width=\textwidth]{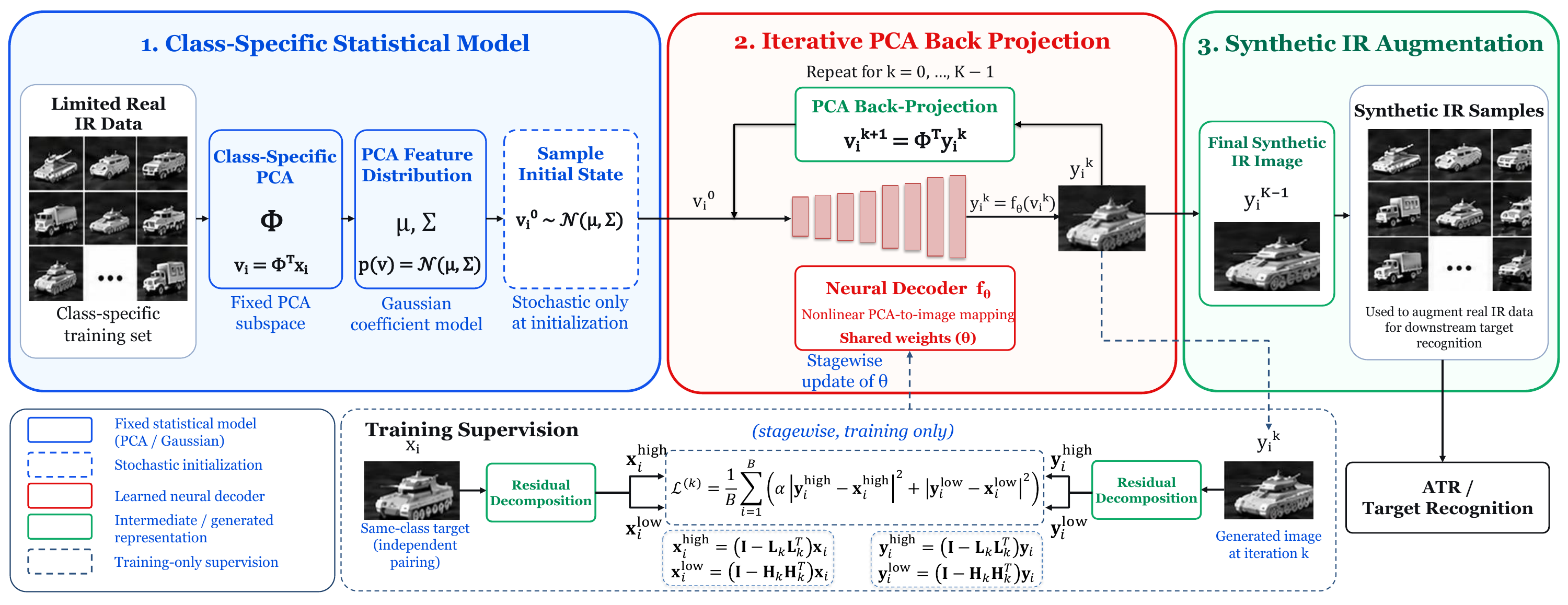}        
    \caption{
    Overview of the proposed PCA-IBP framework for synthetic IR augmentation.
    \textbf{(1) Class-Specific Statistical Model:}
    Real IR training images are represented using a fixed PCA basis
    $\mathbf{\Phi}$, with coefficients
    $\mathbf{v}_i=\mathbf{\Phi}^{T}\mathbf{x}_i$
    modeled by a Gaussian distribution
    $\mathcal{N}(\boldsymbol{\mu},\mathbf{\Sigma})$.
    Each real training image is independently paired with a randomly
    sampled PCA feature vector.
    \textbf{(2) Iterative PCA Back Projection:}
    The decoder $f_{\theta}$ generates an image
    $\mathbf{y}_i^{k}=f_{\theta}(\mathbf{v}_i^{k})$,
    which is reprojected into the fixed PCA space as
    $\mathbf{v}_i^{k+1}=\mathbf{\Phi}^{T}\mathbf{y}_i^{k}$
    for the next iteration.
    During training, the PCA basis is partitioned into
    $\mathbf{L}_k$ and $\mathbf{H}_k$, containing the first $k$
    and remaining $d-k$ basis vectors, respectively.
    The real target $\mathbf{x}_i$ and the generated image
    $\mathbf{y}_i^k$ undergo the same residual decomposition,
    yielding high- and low-frequency residuals
    $(\mathbf{x}_i^{\mathrm{high}},\mathbf{x}_i^{\mathrm{low}})$
    and
    $(\mathbf{y}_i^{\mathrm{high}},\mathbf{y}_i^{\mathrm{low}})$,
    respectively, where the generated-image residuals are
    computed at iteration $k$.
    A weighted residual reconstruction loss assigns weight
    $\alpha$ to the high-frequency residual error and unit
    weight to the low-frequency residual error.
    Training is stagewise, without backpropagation through
    the complete iterative trajectory.
    \textbf{(3) Synthetic IR Augmentation:}
    After $K$ decoder evaluations, the final output
    $\mathbf{y}_i^{K-1}$ is retained as a synthetic IR sample
    and combined with real observations for downstream ATR training.
    }
    \label{fig:system_diagram}
\end{figure*}

Recent thermal synthesis increasingly focuses on visible-to-infrared translation. PID incorporates physics-informed constraints into diffusion-based translation~\cite{mao2026pid}, DiffV2IR combines diffusion with vision-language information~\cite{ran2025diffv2ir}, and F-ViTA uses foundation-model guidance for visible-to-thermal synthesis~\cite{paranjape2026fvita}. Such approaches exploit visible imagery or large pretrained visual priors. In contrast, we consider a complementary setting in which generation must be learned directly from a limited collection of IR observations without requiring visible-spectrum inputs.

Learning high-capacity generative models from small datasets remains challenging. Limited-data GANs are susceptible to discriminator overfitting and mode collapse, motivating techniques such as adaptive discriminator augmentation~\cite{karras2020ada}. Few-shot diffusion methods similarly employ transfer learning and regularization to adapt expressive generative models to small target-domain datasets~\cite{giannone2022fewshot,zhu2025domainstudio}. Recent analysis further suggests that diffusion-model memorization can emerge earlier as training-set size decreases~\cite{bonnaire2025memorization}.

These limitations are particularly relevant to specialized sensing modalities, where labeled observations can be costly and sparse. Structured priors can reduce the portion of the data distribution that must be learned entirely by a neural network. For example, $\Phi$-GAN incorporates physics-inspired structure for SAR generation under limited data~\cite{zhang2025phigan}. Our work follows a related motivation for IR sensing, but introduces structure through an explicit statistical image subspace rather than a physical simulator.

PCA and related linear subspace methods have long been used for compact image representation and synthesis. Probabilistic PCA provides a Gaussian latent interpretation of such representations, while mixtures of probabilistic PCA extend them to multimodal distributions~\cite{tipping1999ppca,tipping1999mppca}. Classical representations have also been combined with nonlinear neural decoding. Dosovitskiy and Brox demonstrated neural inversion of fixed representations such as HOG and SIFT~\cite{dosovitskiy2016inverting}, while nonlinear morphable models use neural decoders to recover appearance beyond conventional linear PCA mappings~\cite{tran2018nonlinear}.

Iterative neural refinement likewise has substantial precedent. Denoising autoencoders learn mappings toward the data manifold~\cite{vincent2010stacked}, while generalized denoising autoencoders and Generative Stochastic Networks repeatedly apply learned reconstruction operators to define generative transitions~\cite{bengio2013generalized,bengio2014gsn}. Related approaches such as Infusion Training and Variational Walkback iteratively transform generated states toward realistic regions of the data distribution~\cite{bordes2017infusion,goyal2017variational}.

%% file: sec/3_method.tex
\section{Image generation using PCA features with iterative back projection}
\label{sec:method}

Given a limited collection of IR observations from a target class, our objective is to generate additional class-consistent samples for downstream recognition. As illustrated in Fig~\ref{fig:system_diagram}, the framework consists of three stages: \textbf{(1) class-specific statistical modeling }and generation of PCA features, (2) learning to generate images using PCA features and \textbf{iterative  back projection}, and (3) \textbf{generating synthetic IR images} for training the ATR classifier. Rather than learning the actual distribution of the images for each class with a large generative model (which will not be effective due to limited sample size of real IR data), we utilize their low dimensional PCA representation along with a compact nonlinear decoder to generate new images. 

\textbf{Class-specific statistical modeling.} As shown in Fig~\ref{fig:system_diagram}, the PCA features of each class are used to estimate the parameter of  a class-specific multivariate Gaussian distribution. Assume that the dataset contains $C$ different classes, each with $N$ training images. Let $\mathbf{x}_{i}^{j}$ represent the $i$-th training image, $1 \leq i \leq N$, of the $j$-th class, $1 \leq j \leq C$. 
Further, let
\begin{equation}
\mathbf{m}^{j}
=
\frac{1}{N}
\sum_{i}\mathbf{x}_{i}^{j}
\label{eq:mean_image}
\end{equation}
represent the mean image and
\begin{equation}
\textbf{R}^j = \frac{1}{N} \textbf{X}^j (\textbf{X}^j)^T.
\label{eq:correlation_matrix}
\end{equation}
represent the correlation matrix of the images of class $j$ and $\textbf{X}^j = [\mathbf{x}_1^j \; \mathbf{x}_2^j \; \cdots \; \mathbf{x}_{N}] \in \mathbb{R}^{D \times N}$ is the class-specific data matrix. In the following discussion, we drop the superscript $j$ for the sake of simplicity with the understanding that all quantities are class-specific. The matrix in Eq~\eqref{eq:correlation_matrix} can be written as
$\mathbf{R}=\mathbf{\Phi\Delta}\mathbf{\Phi}^{T}$, where the columns of $\mathbf{\Phi}$ (i.e. $\phi_{i}$, $1 \leq i \leq D$) are the eigenvectors of $\mathbf{R}$, and the diagonal elements of $\mathbf{\Delta}$ are the corresponding eigenvalues $\lambda_{i}$. Here, $D$ represents the dimension of the image space. Using the $d$ dominant features of the PCA decomposition yields a lower-dimensional embedding of the data, where $d < D$. The PCA feature vectors are simply given by

\begin{equation}
\mathbf{v}_{i}
=
\mathbf{\Phi}^{T}\mathbf{x}_{i}
\label{eq:pca_features}
\end{equation}

while the images can be reconstructed as
$\mathbf{x}_{i}=\mathbf{\Phi}\mathbf{v}_{i}$. The distribution of $\mathbf{v}_{i}$ is modeled as a multivariate Gaussian, and written as
$p(\mathbf{v})=N(\mathbf{\mu},\mathbf{\Sigma})$, where $\mu =E\{\textbf{v}\} $,  $ \mathbf{\Sigma}=E\{(\textbf{x}-\mu)(\textbf{x}-\mu)^T\}$, and $E\{.\}$  is the expectation operator.  It should be noted that these parameters  can be directly obtained as $ \mu=\mathbf{\Phi}^{T}\mathbf{m}$  and $\mathbf{\Sigma}=\mathbf{\Delta}$, and  also readily estimated using the feature vectors of each class. Thereafter, random feature vectors can be generated as

\begin{equation}
\widehat{\mathbf{v}}
=
\left(\mathbf{\Sigma}\right)^{1/2}\mathbf{z}
+
\mathbf{\mu}
\label{eq:random_features}
\end{equation}
where $\mathbf{z}$ is a vector of independent, zero-mean, unit variance Gaussian random numbers.

\textbf{Iterative PCA Back Projection.}
Let $f_{\theta}:\mathbb{R}^{d}\rightarrow\mathbb{R}^{D}$ denote the class-specific decoder network, whose parameters $\theta$ are trained to generate the images using IBP. At the start of the training process, we draw $N$ random samples from $p(\mathbf{v})$, and arbitrarily pair each of them with one of the real training images. The goal is to teach the network to reconstruct a particular training image when the corresponding noise vector is presented at the input. Thereafter, the noise vector and the paired training image are fixed for the duration of the training process. For each minibatch, the IBP process learns to iteratively minimize the reconstruction error as follows. Let $\mathbf{v}_{i}^{k}$ denote the $i$-th input feature vector at the start of the $k$-th step of the iteration, with $\mathbf{v}_{i}^{0}$ initialized as the $i$-th random vector drawn at the start of the training process. The output of the decoder network is given by

\begin{equation}
\mathbf{y}_{i}^{k}
=
f_{\theta}\left(\mathbf{v}_{i}^{k}\right),
\qquad
0 \leq k \leq K-1,\;
1 \leq i \leq B
\label{eq:decoder_output}
\end{equation}

where $K$ is the number of iteration steps to be performed and $B$ is the minibatch size. 
 
Instead of directly minimizing the MSE loss between the predicted and the ideal image, we modify the loss function such that the residual error at the low- and high-frequency components is progressively minimized in stages. Specifically, at the $k$-th iteration, we partition $\mathbf{\Phi}$ into two matrices $\mathbf{L}_k$ and $\mathbf{H}_k$ (i.e., $\mathbf{\Phi}=[\mathbf{L}_k \ \mathbf{H}_k]$) such that $\mathbf{L}_k$ contains the first $k$ columns of $\mathbf{\Phi}$ and $\mathbf{H}_k$ contains the remaining $d-k$ columns. Thus, $\mathbf{L}_k^T\mathbf{y}_i$ and $\mathbf{H}_k^T\mathbf{y}_i$ represent the projections of the predicted image $\mathbf{y}_i$ on the low- and high-frequency basis vectors, respectively. The corresponding residuals for the predicted image are then defined as

\begin{equation}
\mathbf{y}_i^{\mathrm{high}}
=
\left(\mathbf{I}-\mathbf{L}_k\mathbf{L}_k^T\right)\mathbf{y}_i
\label{eq:high_residual_pred}
\end{equation}

\begin{equation}
\mathbf{y}_i^{\mathrm{low}}
=
\left(\mathbf{I}-\mathbf{H}_k\mathbf{H}_k^T\right)\mathbf{y}_i
\label{eq:low_residual_pred}
\end{equation}

In a sense, these residual images represent the high and low frequency components that are not well represented in the basis set. Similarly, the residuals for the ideal image $\mathbf{x}_i$ are given by

\begin{equation}
\mathbf{x}_i^{\mathrm{high}}
=
\left(\mathbf{I}-\mathbf{L}_k\mathbf{L}_k^T\right)\mathbf{x}_i
\label{eq:high_residual_real}
\end{equation}

\begin{equation}
\mathbf{x}_i^{\mathrm{low}}
=
\left(\mathbf{I}-\mathbf{H}_k\mathbf{H}_k^T\right)\mathbf{x}_i
\label{eq:low_residual_real}
\end{equation}

The loss function is defined as a weighted MSE between the residual images of $\mathbf{y}_i$ and $\mathbf{x}_i$ as

\begin{equation}
\mathcal{L}^{(k)}
=
\frac{1}{B}
\sum_{i=1}^{B}
\left(
\alpha
\left\|
\mathbf{y}_i^{\mathrm{high}}
-
\mathbf{x}_i^{\mathrm{high}}
\right\|_2^2
+
\left\|
\mathbf{y}_i^{\mathrm{low}}
-
\mathbf{x}_i^{\mathrm{low}}
\right\|_2^2
\right)
\label{eq:weighted_residual_loss}
\end{equation}

where $\alpha$ is chosen to emphasize the error in the high frequency residuals so that the network learns to predict the high frequency details more accurately.

The network is updated at the end of each iteration. The updated PCA feature vector of the predicted image is computed as

\begin{equation}
\mathbf{v}_{i}^{k+1}
=
\mathbf{\Phi}^{T}\mathbf{y}_{i}^{k}
\label{eq:pca_feedback}
\end{equation}

which serves at the input to the network for the next iteration. Training is stagewise: i.e., for a given minibatch, the decoder is updated $K$ times, once for each step of the iteration. This is different than the usual learning strategy where the network is updated once per minibatch.

\textbf{Synthetic image generation.}
Once training is completed, the network generates new images as follows. A random sample
$\mathbf{v}^{(0)}\sim\mathcal{N}(\mathbf{\mu},\mathbf{\Sigma})$
is drawn from the gaussian distribution and presented to the network. The network then performs the same iterative steps as in Eq~\eqref{eq:decoder_output} and Eq~\eqref{eq:pca_feedback}, i.e. \textbf{$\mathbf{x}^{k}=f_{\theta}\left(\mathbf{v}^{k}\right),\quad 0 \leq k \leq K-1,$}
and
\textbf{$\mathbf{v}^{k+1}=\mathbf{\Phi}^{T}\mathbf{x}^{k}$}.
The final output is produced at the end of $K$ steps, resulting in a random image with natural appearance. Repeated coefficient draws produce additional class-specific samples that are combined with the real training imagery for downstream ATR training.

%% file: sec/4_experiments.tex
\section{Experiments}
\label{sec:experiments}

\begin{figure*}[t]
    \centering
    \includegraphics[width=\textwidth]{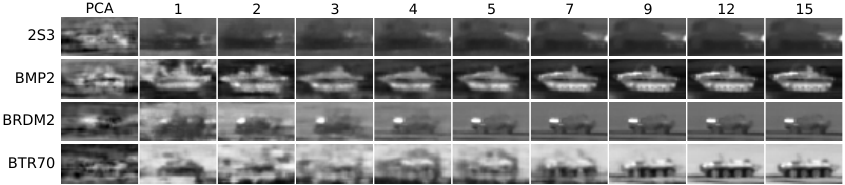}    
    \caption{The rows shows iterative formation of the images. Starting with a random feature vector, the PCA-IBP method iteratively refines the image over 15 successive steps.}
    \label{fig:feedback_trajectory_D15}
\end{figure*}

\begin{figure*}[t]
    \centering
    \includegraphics[width=\textwidth]{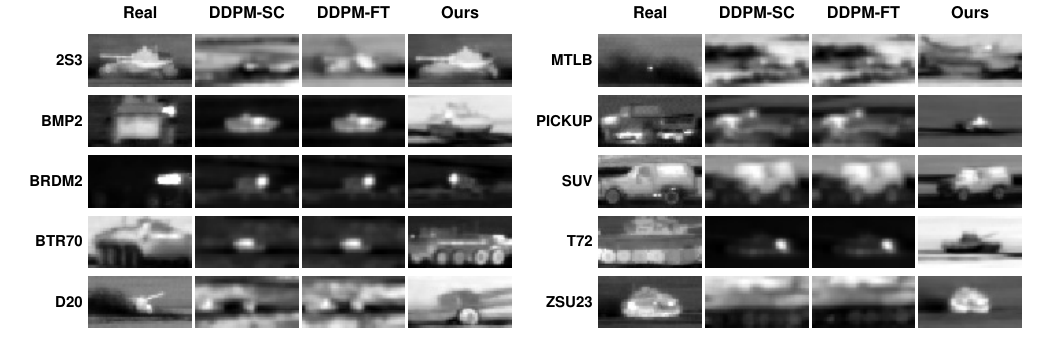}
    \caption{Qualitative comparison of real MWIR target chips and synthetic
samples generated by DDPM-SC, DDPM-FT, and the proposed PCA-IBP method across
all ten target classes. The proposed samples generally exhibit more clearly
defined target structure and morphology than the diffusion-based samples.}
    \label{fig:qualitative_generator_comparison}
\end{figure*}

The dataset we use in our experiments is publicly available and is referred to as the
``DSIAC-ATR Algorithm Development Image database''\cite{dsiac_atr_database}. It was collected by
US Army with the intent of supporting work in the infrared ATR domain. There
are ten vehicle categories consisting of different visually appearing
vehicles: \textbf{2S3, BMP2, BRDM2, BTR70, D20, MTLB, PICKUP, SUV, T72, and
ZSU23}. Each category or target has multiple videos collected during the day
and at night at different ranges (distance from the sensor used for data collection). Each video shows the object moving in two  circles
(also referred to as racetracks). As a result, for each target, there are
images for every $1^\circ$ in azimuth from $0^\circ$ to $360^\circ$. For the
purposes of our experiments, ground truth information was used to extract a
cropped $24 \times 48$ window containing the targets from the larger
$512 \times 640$ sized image frames. In all, the total number of training and testing
images is 10,502 each. The data was collected at ranges between 1000m and 5000m,
in increments of 500m. For our purposes, we limit the farthest testing range
to 3500m since beyond that the targets are too small to be recognizable.

For large data sets, it is customary to use most of the data (e.g 80\%) for
training, and a smaller subset (e.g. 20\%) for testing. Since training data
for ATRs is invariably limited, the variations in nature encountered during
tests cannot be fully represented by the training set. Therefore, the test
set for ATR cannot be a small subset of the available data, nor
a close variant of the training samples. Motivated by such considerations,
the classifier and generators were trained and tested on images from different ranges and
racetracks. Specifically, the images at 1000, 2000, and 3000 m range were
used for training, while the images at 1500m, 2500m, and 3500m ranges were
used for validation and testing. This resulted in  4,201 validation images and 6301 test images.

\subsection{Training set with range tolerance}
\label{sec:range_tolerance}
It should be noted that the range information provided in the metadata represents the distance between the
sensor and the center of the racetrack. The actual distance of the target
from the sensor varies considerably depending on its location around the
racetrack.

To improve the range tolerance, we resize the training
images to mimic the target's appearance at varying distances. For each
training image, five scaled versions are created to simulate images that are
$\pm 200$m of the next closest testing range. Thus, to improve robustness
around 1500m testing range, the training images at 1000m were scaled to match the size of the target at distances between 1300m and 1700m in increments of 100m. The same was done using
the training images at 2000m and 3000m to mimic variations around 2500m and
3500m testing ranges, respectively. This produces additional 52,510 scale
augmented samples from the original 10,502 real training images, yielding a total of 63,012
images for generator training. The trained generator was then used to produce a pool of 52,510 synthetic images which were added to the data set for training the classifier.

\subsection{Image generation results}

Fig \ref{fig:feedback_trajectory_D15} shows examples of images generated over 15 steps by the proposed PCA-IBP method for the four targets, viz 2S3, BMP2, BRDM2, and BTR70. In each row, the very first image is produced by the network in response to a random feature vector. The subsequent images illustrate the refinement obtained after successive iterations. Although the object is fairly well formed after the first four iterations, the finer details and features continue to be refined as the iterations proceed.

Fig \ref{fig:qualitative_generator_comparison} compares examples of images generated by diffusion methods DDPM-SC which is trained from scratch using random initialization, DDPM-FT which is initialized from the pretrained \texttt{google/ddpm-cifar10-32} CIFAR-10 checkpoint\cite{google_ddpm_cifar10_32} , and the proposed method across all ten target classes against the real MWIR target chips. The diffusion based samples exhibit blurred target boundaries and reduced structural detail in some cases, whereas the proposed method tends to produce more sharply defined target boundaries and structure.

\begin{table}[t]
\centering
\caption{Downstream ATR accuracy (\%) on held-out real MWIR imagery
at different real training-data fractions.
}
\label{tab:main_results_fractions}

\setlength{\tabcolsep}{3pt}
\resizebox{\linewidth}{!}{%
\begin{tabular}{lcccccc}
\toprule
& \multicolumn{3}{c}{MobileNetV2}
& \multicolumn{3}{c}{DeiT-Tiny} \\
\cmidrule(lr){2-4}
\cmidrule(lr){5-7}
Training Condition
& 100\% & 50\% & 25\%
& 100\% & 50\% & 25\% \\
\midrule

Real
& 71.13 $\pm$ 2.84
& 71.77 $\pm$ 1.50
& 67.20 $\pm$ 0.37
& 77.20 $\pm$ 4.53
& 73.34 $\pm$ 4.14
& 69.68 $\pm$ 2.50 \\

Real + Aug.
& 75.28 $\pm$ 0.55
& 76.35 $\pm$ 1.59
& 72.48 $\pm$ 1.33
& 79.24 $\pm$ 2.14
& 75.09 $\pm$ 2.33
& 72.76 $\pm$ 1.45 \\

Real + DDPM-SC
& 78.26 $\pm$ 4.66
& 78.86 $\pm$ 0.85
& 74.02 $\pm$ 0.63
& 78.52 $\pm$ 2.26
& 77.12 $\pm$ 1.14
& 74.95 $\pm$ 1.32 \\

Real + DDPM-FT
& 70.50 $\pm$ 2.67
& 79.43 $\pm$ 0.92
& 73.90 $\pm$ 0.45
& 78.37 $\pm$ 0.16
& 77.26 $\pm$ 2.21
& 74.06 $\pm$ 2.70 \\

\textbf{Real + Ours (ResNet)}
& \textbf{80.57 $\pm$ 2.00}
& \textbf{81.59 $\pm$ 1.17}
& \textbf{75.54 $\pm$ 1.25}
& \textbf{82.75 $\pm$ 0.64}
& \textbf{82.12 $\pm$ 0.75}
& \textbf{78.49 $\pm$ 0.82} \\

\bottomrule
\end{tabular}%
}
\end{table}





\subsection{ATR Classifier Training and Testing}

In order to improve the performance of target classifiers, we generated 52,510 synthetic images using the proposed PCA-IBP method as well as data augmentation and the two DDPM networks. These images were used along with the real data to train two different classifier architectures, viz. MobileNetV2, a convolutional neural network backbone, and DeiT-Tiny, a vision transformer. Both classifier networks were pre-trained on the ImageNet \cite{deng2009imagenet} dataset. The rows of Table \ref{tab:main_results_fractions} show the five different evaluation and the columns show different data settings for the classifiers and the results obtained for each case. The first row shows the baseline performance of the two classifiers when trained using only the real images. The second row shows the effect of using conventional stochastic data augmentation along with real images. The next two rows show results obtained when images generated using the DDPM methods which are used in addition to the real images for classifier training. The last row shows the performance of the classifiers when they are trained using the synthetic images generated by our proposed method in addition to the real images. In all cases, quantitative results are reported as midpoint $\pm$ band (range of observed variations) over three fixed seeds.

We observe that both classifiers perform best when trained using images generated by our method whereas real data are limited (row 5 of Table \ref{tab:main_results_fractions}). Compared to the baseline performance, this gain is most noticeable for MobileNetV2 (\textbf{increase of 13\%}) , although the improvement for DeiT-Tiny is also noteworthy (\textbf{increase of 7\%}). The impact of images generated using DDPM networks is comparable to conventional data augmentation. However, our method leads to statistically significant improvement in performance compared to conventional data augmentation. The benefits of PCA-IBP extend to low data settings. With only 50\% of the real training data, PCA-IBP achieves accuracies of 81.59\% and 82.12\% for MobileNetV2 and DeiT-Tiny, representing improvements of 9.82 and 8.78 percentage points over their respective real-only baselines. At the more challenging 25\% training-data fraction, PCA-IBP achieves 75.54\% and 78.49\% accuracy, improving upon real-only training by 8.34 and 8.81 percentage points, respectively. These findings indicate that PCA-IBP remains consistently better than DDPM and data augmentation even when the available real training data are substantially reduced.

%% file: sec/5_comp_ablation.tex
\section{Computational Efficiency and Ablation Studies}
\label{sec:computational_efficiency_ablations}

\begin{table}[t]
\centering
\caption{Computational comparison for generating a 52,510-image synthetic pool. Parameter counts correspond to the complete ten-class generator system.}
\label{tab:compute_results}
\resizebox{\columnwidth}{!}{
\begin{tabular}{lccc}
\toprule
Generator
& Parameters
& Generation Time
& Throughput \\
\midrule

DDPM (SC/FT)
& 357.46M
& $369.87\pm1.28$ min
& 2.366 img/s \\

\textbf{Ours (ResNet)}
& \textbf{145.76M}
& \textbf{85.42$\pm$3.13 s}
& \textbf{615.28 img/s} \\
\bottomrule
\end{tabular}}
\end{table}

\begin{figure*}[t]
    \centering
    \includegraphics[width=\textwidth]{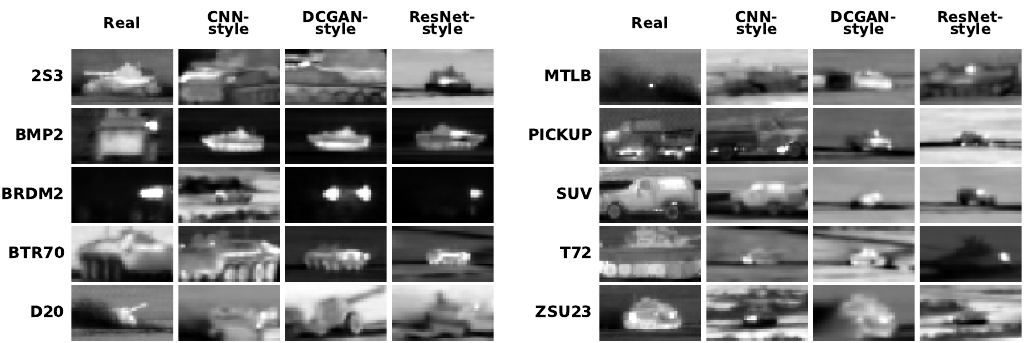}
    \caption{
    Qualitative comparison of real MWIR target chips and synthetic
samples generated using CNN-style, DCGAN-style, and ResNet-style decoders
within the same proposed framework.
    }
    \label{fig:decoder_architecture_ablation}
\end{figure*}
In this section we discuss controlled ablations of some of the key design choices for the proposed generator. Unless otherwise stated, all ablations use the same dataset partitions, generator-training protocol, synthetic sample count, downstream classifiers, and three experimental seeds as the main experiments. Table \ref{tab:compute_results} shows the number of trainable parameters, time required to generate all the synthetic images, and number of images generated per second. All models were evaluated on an NVIDIA RTX 6000 Ada Generation GPU. Timed GPU operations are synchronized and exclude disk-serialization overhead. The ResNet model employed in our  method requires less than half the number of parameters in the DDPM networks. The time required to generate the images using our method is approximately 85 seconds, which is two orders of magnitude less compared to approximately 370 minutes for the diffusion techniques. The superior throughput efficiency during inference is also evident. The proposed PCA-IBP method generates over 615 images per second whereas the DDPM networks which generate less than 3 images per second.

\begin{figure}[t]
    \centering
    \includegraphics[width=\columnwidth]{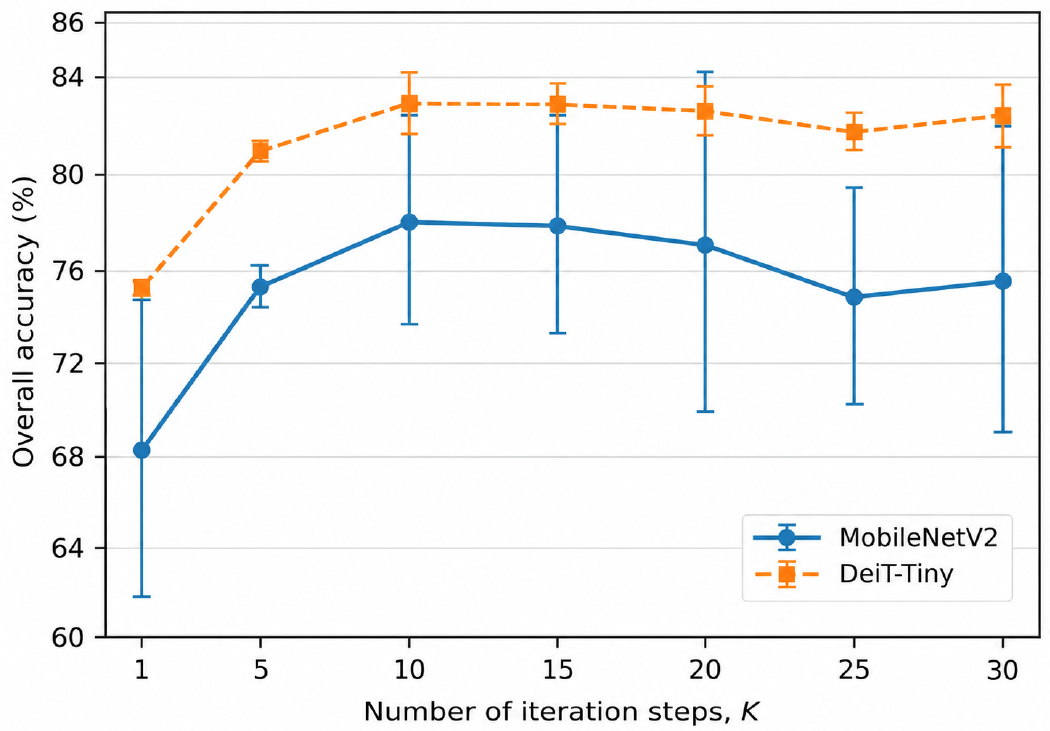}
    \caption{Effect of feedback depth on downstream ATR accuracy. Points show midpoint accuracy and error bars denote band (range of observed variations) over 3 seeds.}
    \label{fig:feedback_depth_accuracy}
\end{figure}

\subsection{Number of Iteration steps for image generations}

We vary the number of iteration steps over $K\in\{1, 5,10,15,20,25,30\}$, with the same value of $K$ being used for training and inference. Thus, the generator is re-trained for every choice of $K$, and the classifier is then trained again using the resulting synthetic images. The PCA basis remains the same for all cases. Fig \ref{fig:feedback_depth_accuracy} shows the observed accuracies of the two classifier networks as $K$ varies from 1 to 30. It should be noted that K=1 represents no back projection steps for refinement, and network is trained to generate the image in a single step. 
It is clear that iterations for K $>$  1 reveals substantial gains in downstream ATR accuracy, highlighting the importance of IBP over single step refinement.
We see that overall performance does not improve beyond 15 iteration. In fact, a slight degradation in performance is seen if the number of iterative steps is increased beyond 15.


\subsection{Decoder Architecture}

\begin{table}[t]
\centering
\caption{Decoder architecture ablation. Classification performance measured via accuracy is given by midpoint $\pm$ band (range of observed variations) over 3 seeds. Generation time denotes the time required to synthesize one 52,510-image pool.}
\label{tab:decoder_ablation}
\resizebox{\columnwidth}{!}{
\begin{tabular}{lcccc}
\toprule
Decoder & Params. & Gen. Time & MobileNetV2 & DeiT-Tiny \\
\midrule
DCGAN-style
& 55.24M
& $61.91 \pm 3.86$ s
& $76.20 \pm 1.21$
& $82.07 \pm 0.53$ \\

CNN-style
& 65.60M
& $78.37 \pm 6.09$ s
& $77.87 \pm 4.56$
& $\mathbf{82.90 \pm 0.81}$ \\

ResNet-style
& 145.76M
& $85.42 \pm 3.13$ s
& $\mathbf{80.57 \pm 2.00}$
& $82.75 \pm 0.64$ \\
\bottomrule
\end{tabular}}
\end{table}

The baseline performance reported in Table \ref{tab:main_results_fractions} was obtained using a custom ResNet-style decoder network consisting of three residual upsampling stages for image generation. To assess the impact of the generator's decoder network, the generator was also trained using a DCGAN-style decoder that uses sequential $4\times4$, stride-2 transposed-convolution stages with batch normalization, but without residual connections and a simple CNN decoder that uses a sequential stack of transposed-convolution layers without residual connections. The results of this experiment are shown in Table \ref{tab:decoder_ablation}. We see that the ResNet decoder leads to the best results for MobileNetV2. There is less variation in classification accuracy for the DeiT-Tiny network, and all three decoders lead to similar classification accuracies. Overall, the ResNet decoder maybe preferred because of the high accuracy achieved by both classifier networks. Even though it has the largest number of parameters, the time required to generate the images is not significantly greater than that required by the other decoders. The images in Fig \ref{fig:decoder_architecture_ablation} qualitatively compares the effect of decoder architecture within the proposed framework across all ten target classes. Despite the same underlying statistical representation and IBP procedure, the CNN-style, DCGAN-style, and ResNet-style decoders produce noticeably different target appearances. Qualitatively, the ResNet-style decoder appears to preserve stronger target boundaries in most cases.

\subsection{Effect of Synthetic Data Quantity}

\begin{table}[t]
\centering
\caption{Effect of synthetic data quantity on downstream ATR
accuracy (\%). Range-aware resized images directly augment the 10,502 real
training data with 52,510 resized images, whereas our method
uses synthetic images generated by the ResNet-style decoder.
}
\label{tab:synthetic_scaling}
\small
\setlength{\tabcolsep}{4pt}
\resizebox{\columnwidth}{!}{%
\begin{tabular}{lccc}
\toprule
\textbf{\shortstack{Training\\Condition}} &
\textbf{\shortstack{Synthetic\\Images}} &
\textbf{\shortstack{MobileNetV2}} &
\textbf{\shortstack{DeiT-Tiny}} \\
\midrule
Real + Resized
    & 0 & 78.01 $\pm$ 0.79 & 83.28 $\pm$ 0.76 \\
Real + Ours
    & 52,510 & 80.57 $\pm$ 2.00 & 82.75 $\pm$ 0.64 \\
Real + Ours
    & 105,020 & \textbf{85.07 $\pm$ 0.84}
    & \textbf{84.00 $\pm$ 1.34} \\
Real + Ours
    & 157,530 & 84.82 $\pm$ 0.13 & 83.53 $\pm$ 0.67 \\
\bottomrule
\end{tabular}%
}
\end{table}

In our experiments, the generator is trained using the
available real images and their five range aware resized
variants. One could instead use these resized images
directly for training the ATR classifier, without
training an image generator. However, a potential
advantage of the proposed approach is that once the generator
has been trained, it can produce a much larger number
of synthetic images without requiring additional real
observations.

To investigate this, we first trained the classifiers
using the 10,502 real images and 52,510 resized
images. We then compared this baseline with classifiers
trained using real and  synthetic image in quantities of 52,510,
105,020, and 157,530.
The same pretrained generator was used throughout,
and the larger synthetic pools were constructed by
adding newly generated samples to the existing pools.
The classifier training procedure was kept unchanged.

The results are presented in
Table~\ref{tab:synthetic_scaling}. We observe that
directly augmenting the real training data with
resized images achieves 78.01\% and 83.28\%
accuracy with MobileNetV2 and DeiT-Tiny, respectively.
When the number of synthetic images are increased to
105,020, the corresponding accuracies improve to
85.07\% and 84.00\%. Thus, training the generator
using the resized observations and subsequently
generating additional synthetic samples lead to
better classification performance than using the
resized images directly.
Interestingly, further increasing the synthetic
samples to 157,530 does not improve the average
classification accuracy.  Overall, the results
demonstrate the utility of the proposed generator
for expanding the training data beyond the available
real observations and their geometrically resized
variants.

%% file: sec/6_conclusion.tex
\section{Conclusion}
\label{sec:conclusion}

We have introduced PCA-IBP, a simple and light weight method  for generating images using PCA features. Although the PCA is a well known linear subspace for image representation, the lower dimensional manifold of the PCA features cannot be linearly modeled for image generation. However, we show that a non-linear decoder can generate images in the PCA subpace by employing an iterative back-projection technique. Essentially, the network learns to iteratively "move" an initial random starting point to stable points on the PCA manifold which correspond to realistic images. At each step, the image formed by the network is projected back into the PCA subspace, and the resulting feature vector is given to the decoder again to regenerate the updated image. After a few iterations, this process results in a natural looking image which lies in the PCA subspace of the training images. A key advantage of the proposed method is that it eliminates the need for an encoder network, and thereby reduces the number of learnable parameters. Using the predefined PCA subspace also constrains the learning process, which in turn allows the decoder to be trained using fewer training images. Our primary goal however is not the generation of photo-realistic images, but rather to generate class-specific synthetic images which can be used to train IR ATR classifiers. Experiments were performed using the DSIAC MWIR data set which contains images of 10 different ground targets. Performance baselines were established by training and testing the classifier networks  using only real images (both with and without data augmentation).  We compared these results to the performance of classifiers which were trained using both real and synthetic data. It was observed that incorporating synthetic images generated by our PCA-IBP method leads to better classification performance than those generated by diffusion techniques. Ablation studies were also performed using two different classifier architectures, and three different decoder networks for the image generator.  Equally importantly we observed that image generation using the proposed PCA-IBP method is over two orders of magnitude faster than diffusion techniques, while requiring less than half the number of learnable parameters. Along with the performance results, this attests to the "frugal" nature of the PCA-IBP method and its suitability for data efficient image synthesis for training IR ATR classifiers.